\documentclass[lettersize,journal]{IEEEtran}

\usepackage{amsmath,amsfonts}
\usepackage{algorithm}
\usepackage{array}
\usepackage[caption=false,font=normalsize,labelfont=sf,textfont=sf]{subfig}
\usepackage{textcomp}
\usepackage{stfloats}
\usepackage{url}
\usepackage{verbatim}
\usepackage{graphicx}
\usepackage{cite}

\usepackage{subfig}
\usepackage{multirow}
\usepackage{amssymb}
\usepackage{makecell}
\usepackage{xcolor}

\usepackage{algpseudocode}
\usepackage{multirow}

\usepackage{mathtools} 
\usepackage{booktabs} 
\usepackage{amsmath} 
\usepackage{amsthm} 
\usepackage{color} 
\usepackage{colortbl} 
\usepackage{bm} 
\usepackage{float} 

\definecolor{rblue}{rgb}{0,0.5,1}
\usepackage[bookmarks=false]{hyperref}
\usepackage{cleveref}
\hypersetup{colorlinks=true,linkcolor=red,citecolor=rblue}

\begin{document}

\title{MLLM-guided Visible–Event Moving Object Detection with Motion-Discriminative Learning}

\author{
Qianjun Zhang\IEEEauthorrefmark{1},
Jie~Liao\IEEEauthorrefmark{1},
Hao~Zhou,
Wanan Liu,
Donghai Zhai\IEEEauthorrefmark{2},
Xu~Zhang\IEEEauthorrefmark{2},\\
Jin~Yuan,
Zichen Xu,
and Shuai Ma
\thanks{Q. Zhang, and Donghai Zhai are with the School of Computing and Artificial Intelligence, Southwest Jiaotong University, Sichuan 611756, China.}
\thanks{J. Liao, and J. Yuan are with the College of Computer Science and Electronic Engineering, Hunan University, Changsha 410082, China.}
\thanks{H. Zhou, X. Zhang, and Z. Xu are with the School of Artificial Intelligence, Nanchang University, Nanchang 330000, China.}
\thanks{S. Ma is with the School of Artificial Intelligence, Nanchang University, Nanchang 330000, China, and also with the School of Computer Science and Engineering, Beihang University, Beijing 100191, China.}
\thanks{Wanan Liu is with the School of Management, Hangzhou Dianzi University, Hangzhou, 310018, China.}
\thanks{\IEEEauthorrefmark{2}Corresponding authors: Donghai Zhai and Xu Zhang. (E-mail: dhzhai@swjtu.edu.cn, xuzhang1211@ncu.edu.cn.)}
\thanks{\IEEEauthorrefmark{1}Equal contribution.}

}



\maketitle

\begin{abstract}
Compared with conventional object detection, moving object detection (MOD) requires distinguishing moving targets from stationary objects, which often appear as confusing distractors. Existing MOD methods primarily focus on visible-event feature fusion, while overlooking motion-discriminative representations, leading to false detections of stationary objects. 
To address these challenges, we propose MotionDet, a multimodal large language model (MLLM)-guided visible-event moving object detection framework. 
MotionDet adopts a dual-branch Deformable Detection Transformer (Deformable DETR) to independently process visible and event streams, followed by lightweight feature fusion for detection. Specifically, we leverage the semantic knowledge and visual grounding capabilities of MLLMs to generate informative modality-specific object queries, providing semantically guided initialization for DETR. To further enhance motion discrimination, we introduce a Motion-Discriminative Learning (MDL) module with two complementary objectives that promote intra-modal motion discrimination and cross-modal feature alignment. 
To eliminate the computational cost of online MLLM inference, we further develop MotionDet-SD, which distills MLLM-derived regional semantic knowledge into a lightweight student query generator, enabling efficient MLLM-free inference. Extensive experiments on the DSEC-MOD and DELIVER-MOD benchmarks demonstrate that MotionDet achieves competitive state-of-the-art performance, while MotionDet-SD provides a favorable trade-off between detection accuracy and inference latency. Qualitative results further demonstrate the robustness of our methods under adverse weather and sensor degradation.

\end{abstract}


\section{Introduction}

\begin{figure}[ht!]
    \centering
    \includegraphics[width=1.\linewidth]{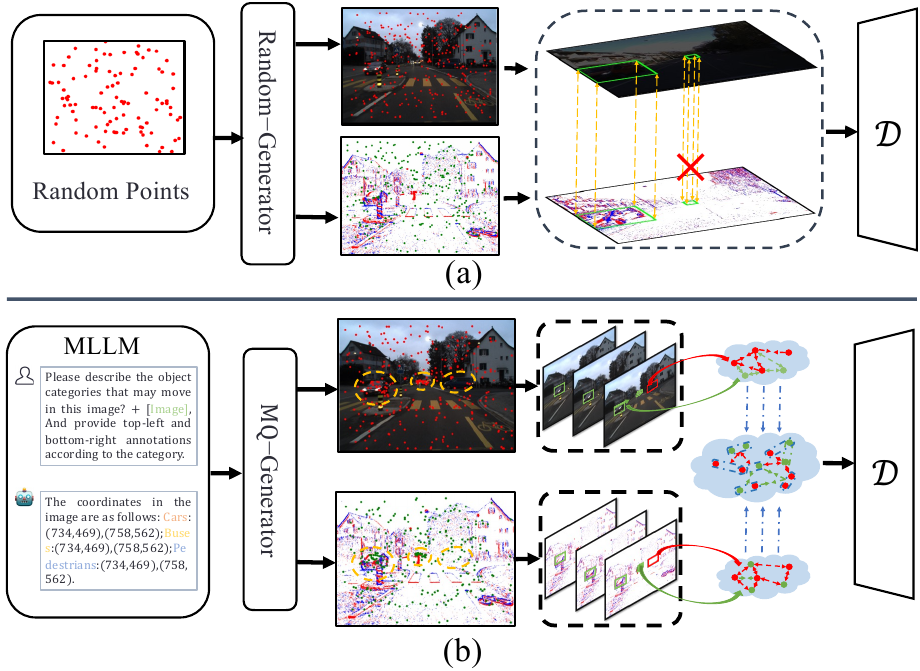}
    \vspace{-1.5em}
    \caption{Motivation of the proposed framework compared to conventional methods. 
    (a) Conventional query-based approaches relying on randomly initialized reference points may lack explicit semantic guidance, while feature fusion alone may provide insufficient motion discrimination. 
    (b) Our framework leverages MLLM-derived semantic priors for informative query initialization and employs motion-discriminative learning to distinguish moving targets from stationary distractors.}
    \label{fig:motivation}
    \vspace{-1.3em}
\end{figure}

Moving Object Detection (MOD) has garnered increasing attention due to its broad range of applications, including autonomous driving~\cite{10161563,li2023bi, 11124466}, human--computer interaction~\cite{zhang2024pvpuformer,ravi2025sam2}, and scene understanding~\cite{zhang2025sgdiff,zhang2026cross}. However, traditional MOD approaches with visible-spectrum frequently experience significant performance degradation under challenging illumination conditions, such as nighttime or tunnel environments, due to limited visibility and strong environmental interference~\cite{10044460,zhang2026scene}. To address this limitation, recent research has investigated the integration of complementary sensing modalities to enhance detection robustness~\cite{zhang2023cmx,park2023cross,11231423,song2024misaligned}. In particular, event sensors have demonstrated strong potential for MOD due to their inherent complementarity and compatibility with visible sensors~\cite{9812059,10658326}. This advantage primarily arises from their asynchronous, high-temporal-resolution, and change-driven sensing paradigm, enabling rapid and precise capture of motion characteristics even in adverse lighting scenarios~\cite{9711380}.

Existing visible--event fusion methods~\cite{9812059,10161563,liu2024enhancing} predominantly adopt a feature-fusion paradigm for MOD, extracting modality-specific features using independent backbones and subsequently integrating them to localize moving targets. However, in real-world applications, event features can be significantly influenced by internal sensor noise or external illumination variations, where pixel brightness fluctuations produce false events. Moreover, camera-induced motion can generate event responses from stationary objects, making it challenging to distinguish genuine object motion from background interference. This may lead to stationary objects being incorrectly identified as moving targets. Although visible images provide complementary appearance and semantic information, conventional fusion strategies may not adequately capture the differences between moving targets and stationary distractors. Consequently, learning motion-discriminative representations within and across modalities remains essential for accurate MOD.

A critical limitation of some query-based detectors~\cite{cao2024embracing,helvig2024caff,yuan2025unirgb} is their reliance on randomly initialized reference points or learnable queries without explicit semantic guidance. As illustrated in \Cref{fig:motivation}(a), such initialization provides limited prior information about potential moving targets, which may cause attention to focus on irrelevant background regions. This can hinder efficient convergence and accurate object localization, particularly in complex environments. In contrast, Multimodal Large Language Models (MLLMs) possess rich semantic prior knowledge and visual grounding capabilities, offering a promising means of guiding object query initialization. However, semantic priors alone cannot reliably distinguish moving objects from stationary instances of the same category.

To address these challenges, we propose MotionDet, an MLLM-guided visible--event moving object detection framework built upon a dual-branch Deformable DETR architecture. Unlike conventional query initialization strategies that lack explicit semantic guidance, our framework leverages the semantic prior knowledge and visual grounding capabilities of MLLMs to provide informative object queries. As shown in \Cref{fig:motivation}(b), our Motion Query Generator (MQ-Generator) utilizes MLLM-derived semantic representations to guide modality-specific query generation through cross-attention with visible and event features. This guidance enables the detector to aggregate complementary appearance and motion information from semantically relevant regions. Specifically, RGB images are first fed into an MLLM with task-specific prompts to identify semantically movable object candidates and their approximate locations. The resulting semantic representations are then integrated with modality-specific features to generate informative queries for the two DETR decoders, rather than directly using the candidate boxes as query embeddings. The fused multimodal features are subsequently used to generate the final moving-object predictions.
To further refine the modeling of motion cues beyond the limitations of simple cross-modal fusion, we design a Motion Discriminative Learning (MDL) module comprising two complementary losses: an Intra-modal Motion Distinguishable Loss (IMDL) that encourages feature separation between moving targets and negative distractors within each modality, and a Cross-modal Motion Distinguishable Loss (CMDL) that aligns corresponding moving-object representations while enhancing cross-modal discrimination. Consequently, MDL improves the discriminability of motion-related representations within and across the visible and event modalities.
Furthermore, although online MLLM guidance provides informative semantic priors, repeated MLLM inference introduces substantial computational overhead. To address this limitation, we further propose MotionDet-SD, an offline semantic-distilled variant of MotionDet. Specifically, a frozen MLLM provides regional semantic supervision during training, which is transferred to a lightweight student adapter through an Offline Semantic Distillation (OSD) loss. The student subsequently generates scene-adaptive, modality-specific queries without requiring online MLLM inference or teacher-dependent operations at test time. This design retains MLLM-derived semantic guidance while substantially reducing inference latency.
Extensive experiments on the DSEC-MOD and DELIVER-MOD benchmarks demonstrate that our approach achieves competitive state-of-the-art detection performance. 
Notably, MotionDet-SD preserves much of the accuracy gain achieved through online MLLM guidance while substantially reducing inference latency, offering a favorable accuracy--efficiency trade-off. Qualitative results further suggest improved robustness under adverse weather and sensor degradation conditions. The main contributions of this work are summarized as follows:

\begin{itemize}

\item We propose MotionDet, an MLLM-guided visible--event moving object detection framework that leverages semantic priors and visual grounding capabilities to generate informative modality-specific queries through a Motion Query Generator (MQ-Generator).

\item We introduce a Motion-Discriminative Learning (MDL) module comprising complementary intra-modal and cross-modal objectives to enhance feature discrimination between moving targets and negative distractors while improving the alignment of moving-object representations across modalities.

\item We further develop MotionDet-SD, which transfers MLLM-derived regional semantic knowledge to a lightweight student query generator through offline semantic distillation, enabling scene-adaptive query generation without online MLLM inference while maintaining competitive detection accuracy.

\end{itemize}

\section{Related Work}

\subsection{Moving Object Detection}

Existing MOD methods~\cite{liu2023motion,zhao2024motion,hui2024implicit,pan2024ratrack} can be broadly categorized into unimodal and cross-modal approaches. Unimodal MOD methods extract motion cues from a single data modality, such as RGB images or event streams. Representative techniques include multi-view bird's-eye-view (BEV) fusion for moving-obstacle segmentation~\cite{11023148}, stacked autoencoders for motion-state detection~\cite{9922305}, and approaches that exploit optical flow and dynamic points to identify moving objects in video sequences~\cite{10.48550/arXiv.2501.13183}. In addition, FoELS~\cite{Ogawa2025MovingOD} exploits optical flow and texture information to improve motion discrimination, while EMSGC~\cite{9613780} constructs spatio-temporal graphs over event streams to enhance motion segmentation.
Cross-modal MOD methods~\cite{liu2023motion,jhong2025hierarchical} leverage complementary modalities to overcome the limitations of unimodal perception. Early approaches combined optical flow with RGB images, but flow estimation can be unreliable under rapid motion or challenging illumination conditions~\cite{9564662}. More recent studies have explored visible--event fusion, exploiting the high temporal resolution and asynchronous sensing characteristics of event cameras. For instance, RENet~\cite{10161563} combines multi-scale temporal event aggregation with bidirectional feature fusion to improve moving object detection in driving scenarios. Similarly, \cite{10801383} integrates temporal priors from event data to more effectively distinguish genuine moving objects from background motion, while the approach in~\cite{11209195} enhances object tracking by exploiting complementary cross-modal features.

Recent RGB--event detection studies have further investigated adaptive fusion and efficient feature extraction. Sparse-Gated RGB-Event Fusion~\cite{shi2025sparse} combines temporal multi-scale attention with sparse gated fusion to enhance small-object detection under challenging illumination. FocusMamba~\cite{yang2026focus} introduces event-guided collaborative token sparsification to reduce redundant feature processing, while FlexEvent~\cite{lu2025flexevent} explores frequency-adaptive event--frame fusion for object detection at varying operating frequencies. These developments highlight the importance of both complementary feature integration and computational efficiency in RGB--event perception.
Nevertheless, improved cross-modal fusion does not necessarily guarantee sufficient discrimination between independently moving targets and stationary distractors, particularly when event responses are affected by sensor noise or camera motion. Our approach therefore complements visible--event fusion with explicit intra-modal and cross-modal motion-discriminative learning.

\subsection{MLLM-Guided Object Detection}

Multimodal Large Language Models (MLLMs)~\cite{li2023blip,zhu2023minigpt,wang2023visionllm,dai2023instructblip} have recently been explored for object detection, demonstrating their potential to provide semantic guidance and visual grounding capabilities~\cite{11210015}. Existing MLLM-guided detection approaches~\cite{gong2024ml2mg,li2025calibworkflow,chen2026misf} can be broadly categorized into two paradigms. The first employs MLLMs as high-level guidance modules for detection algorithms. For example, Lenna~\cite{Wei2023LennaLE} exploits MLLM token embeddings to generate multimodal representations with semantic and spatial guidance. DetGPT~\cite{pi2023detgpt} leverages user-provided textual descriptions to facilitate semantic object identification, while VisionLLM~\cite{wang2023visionllm} aligns visual and linguistic representations for open-ended object prediction. The second paradigm utilizes MLLMs to refine initial detection results. In this setting, MLLMs further analyze candidate regions generated by conventional detectors to improve detection predictions~\cite{Han_2024_CVPR}.

Despite these advances, MLLM-generated predictions may contain inaccurate localization or spurious semantic proposals. Moreover, direct MLLM inference introduces substantial computational overhead, limiting its applicability to latency-sensitive detection tasks.
Different from these approaches, MotionDet exploits MLLM-derived semantic priors to initialize modality-specific queries through cross-attention with visible and event features, while motion discrimination is learned from annotated moving objects. 
To reduce the dependence on online MLLM inference, MotionDet-SD further transfers regional semantic knowledge to a lightweight student query generator through offline distillation.

\subsection{Distillation-Based Object Detection}

Knowledge distillation (KD) transfers knowledge from a teacher model to a student model, typically aiming to preserve predictive performance while reducing inference complexity~\cite{hinton2015distilling}. Beyond conventional output-level distillation, feature-based approaches transfer intermediate representations to provide richer supervision~\cite{romero2015fitnets}. Cross-modal distillation further enables knowledge transfer between heterogeneous representations, allowing a student to benefit from information available only during training~\cite{gupta2016crossmodal}.
Recent studies have extended knowledge distillation to vision-language and event-based object detection. ViLD~\cite{gu2022openvocabulary} transfers visual and linguistic knowledge from a pretrained teacher to a detector by aligning region-level representations for open-vocabulary detection. Event-Aware Distilled DETR~\cite{rossi2025event} employs RGB-based teacher supervision to improve event-based detection, enabling event-only inference. Similarly,~\cite{zhang2026adaptive} transfers vision-language representations to an event-based student for open-vocabulary object detection. These approaches demonstrate the effectiveness of transferring complementary semantic information to detection models without requiring the same teacher inputs at inference.

Building on this principle, MotionDet-SD introduces Offline Semantic Distillation (OSD) to align regional visual features with cached MLLM-derived semantic representations. Unlike approaches primarily targeting open-vocabulary recognition or event-only detection, MotionDet-SD uses the distilled semantic features to generate scene-adaptive queries for dual-modal moving object detection. This design enables MLLM-free inference while preserving the benefits of semantic-guided query generation.

\begin{figure*}[h]
  \centering
  \includegraphics[width=1.\linewidth]{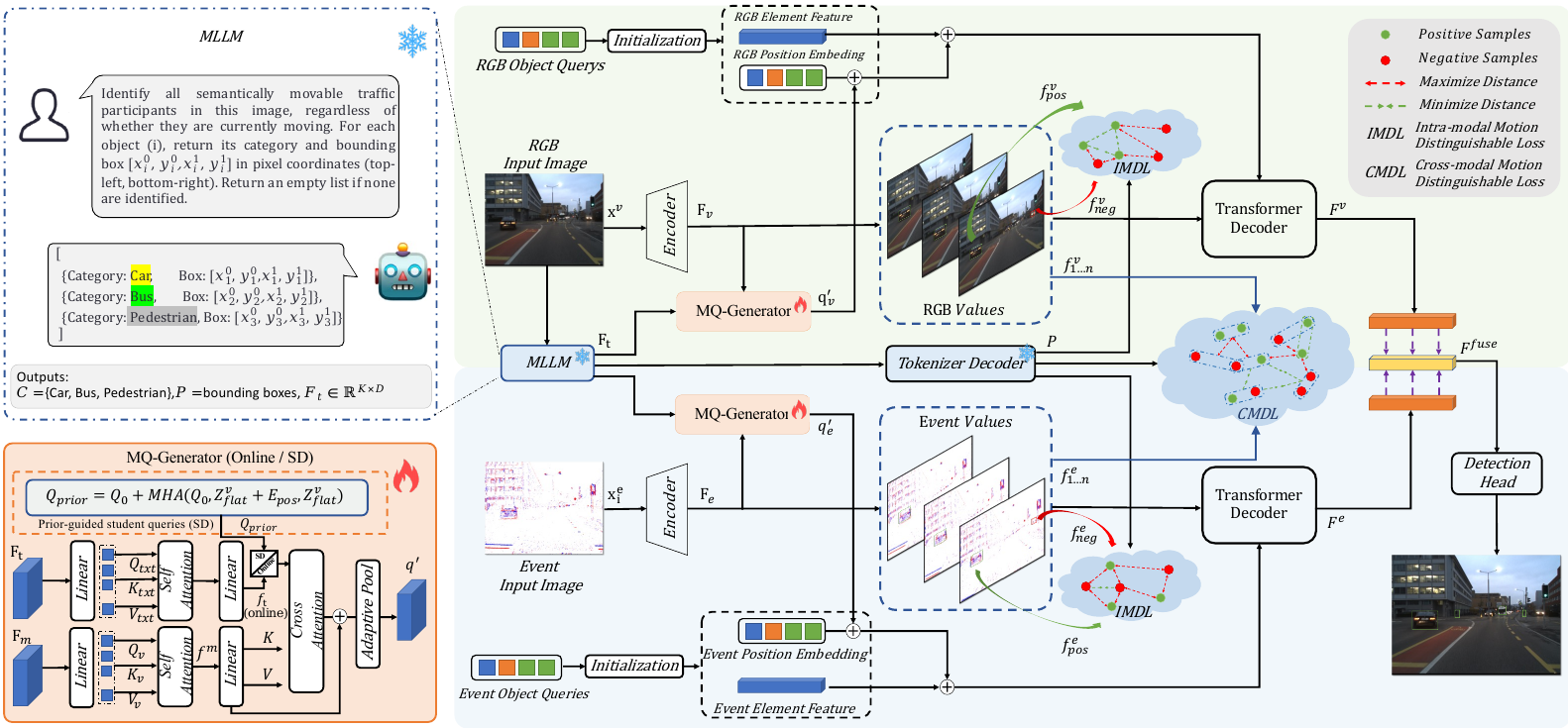}
  \caption{Overview of the proposed MLLM-guided visible-event moving object detection framework (MotionDet). The Motion Query Generator (MQ-Generator) integrates MLLM-derived semantic priors with modality-specific features to generate informative queries for the dual-branch Deformable DETR detector. Motion-Discriminative Learning (MDL), comprising intra-modal (IMDL) and cross-modal (CMDL) losses, enhances motion discrimination and cross-modal feature alignment. The decoder features are subsequently fused for moving-object prediction.  
  }
  
\label{fig:framwork}
\end{figure*}

\section{Methodology}
\subsection{Architecture Overview}
\Cref{fig:framwork} illustrates the proposed MLLM-driven motion discriminative deformable detection Transformer, which adopts a dual-branch Deformable DETR architecture~\cite{DBLP:conf/iclr/ZhuSLLWD21} to process synchronized RGB and event modalities, respectively. Specifically, each branch is composed of an encoder and a decoder, followed by a fusion module that integrates cross-modal representations for moving-object prediction via a detection head. Building on this, our approach first introduces an MLLM-guided Motion Query Generator (MQ-Generator) to initialize  object queries for both branches by leveraging the MLLM's semantic prior knowledge and visual grounding capability; the MQ-Generator supplies informative spatial-semantic queries to accelerate convergence and boost moving-object detection performance.
Furthermore, we design a Motion Discriminative Learning (MDL) module to identify moving and non-moving features, yielding a more robust determination of true moving objects.
To reduce the computational overhead of online MLLM inference, we further propose MotionDet-SD, which transfers MLLM-derived semantic knowledge to a lightweight student query generator through offline semantic distillation, enabling MLLM-free inference.

\subsection{Online MLLM-Guided Query Generation}
Prior studies have demonstrated that initializing object queries with informative spatial and semantic priors—rather than relying on purely stochastic points or static learnable embeddings—significantly accelerates convergence and boosts detection performance in DETR-based frameworks \cite{10655699}. Motivated by this insight, we leverage MLLMs to guide query initialization, capitalizing on two intrinsic strengths of MLLMs: (1) rich open-world semantic knowledge for distinguishing movable object categories from static background structures, and (2) strong zero-shot visual grounding capabilities.
Given an input RGB image $x \in \mathbb{R}^{H \times W \times 3}$, with height $H$ and width $W$, we employ a task-specific textual prompt $S$ to jointly identify semantically movable categories and localize their candidate instances. In a single forward invocation, the MLLM yields the candidate category set, bounding boxes, and associated latent text representations:
\begin{equation}
(\mathbb{C}, P, F_t) = \operatorname{MLLM}(x, S),
\label{eq:eq1}
\end{equation}
where $\mathbb{C} = \{c_o\}_{o=1}^{O}$ denotes the set of distinct category names parsed from the textual response, and $P \in \mathbb{R}^{N \times 4}$ contains the bounding boxes of the $N$ detected candidate instances, with each row retaining its associated category. The notation $F_t \in \mathbb{R}^{K \times D}$ denotes the final-layer hidden representations associated with the $K$ generated response tokens, each of dimension $D$. 
The prompt $S$ is formulated as: 
\textit{``Identify semantically movable vehicle objects in this image, regardless of whether they are currently moving. Return a structured list with one entry per object, containing its category and bounding box as $[x_0, y_0, x_1, y_1]$. Use image-pixel coordinates, where $(x_0, y_0)$ and $(x_1, y_1)$ are the top-left and bottom-right corners. Return an empty list if no such objects are identified.''} 

Next, we introduce the Motion Query Generator (MQ-Generator) to translate the MLLM-derived priors encoded in $F_t$ into modality-specific object queries. Since $F_t$ encapsulates valuable semantic context and implicit coordinate cues of potentially moving objects, the MQ-Generator leverages $F_t$ to probe salient visual appearance and event-driven motion features across modalities. Specifically, given a flattened visual feature $F_v \in \mathbb{R}^{N_v\times C}$  and a corresponding event feature $F_e  \in \mathbb{R}^{N_v\times C}$ with channel dimension $C$ (where $N_v = H_f W_f$ denotes the number of spatial tokens at the feature-map resolution $(H_f, W_f)$),
along with their $F_t$ predicted by the MLLM, the MQ-Generator first projects them into a common feature space using a linear transformation and applies Multi-Head Self-Attention ($\operatorname{MHSA}$) to capture the long-range dependencies and structural relationships within each modality:
\begin{equation}
\begin{aligned}
f_t &= \operatorname{MHSA}(F_t W^t), \\
f^m &= \operatorname{MHSA}(F_m W^m),
\end{aligned}
\label{eq:eq4}
\end{equation}
where $m \in \{v,e\}$ indexes the visible and event modalities,
and $W^t \in \mathbb{R}^{D \times C}$ and
$W^m \in \mathbb{R}^{C \times C}$ are learnable linear
projection matrices.

Rather than initializing the DETR decoder with exclusively random or static learnable queries, our MQ-Generator refines the MLLM-derived priors by aggregating modality-specific cues via Multi-Head Cross-Attention ($\operatorname{MHA}$). Treating the contextualized text representation $f_t$ as the query and the modality features $f^m$ as both key and value, the cross-modal interaction is formulated as:
\begin{equation}
\begin{split}
q'^{m} &= \operatorname{MHA}\!\left(f_t, f^{m}, f^{m}\right) \\
       &= \operatorname{Softmax}\!\left(\frac{Q_t (K^{m})^{\top}}{\sqrt{C}}\right) V^{m},
\end{split}
\label{eq:eq5}
\end{equation}
where $C$ denotes the feature channel dimension. 
Through this attention mechanism, the semantic queries guide the aggregation of informative visual appearance and event-based motion cues, yielding modality-enriched query features $q'^{m} \in \mathbb{R}^{K \times C}$—generating one $C$-dimensional feature vector per response token while maintaining strict index alignment across both modalities.

In our online configuration, these MLLM-guided queries $q'^{m}$ are concatenated with a set of learnable baseline queries to ensure a robust recall path for objects potentially missed by the MLLM. Ultimately, these hybrid queries are fed into the downstream DETR decoder, where the final bounding boxes and true motion states are predicted directly by the detector rather than copied from the coarse prior $P$.

\subsection{Offline Semantic-Distilled Query Generation}
\label{sec:offline_distillation}
While the online MLLM-guided query path provides rich semantic-spatial priors, invoking a large vision-language model at test time incurs substantial computational latency. To eliminate this runtime bottleneck for latency-sensitive deployment, we propose MotionDet-SD, which replaces the text-dependent online query path with a lightweight student query generator via feature-level knowledge transfer~\cite{hinton2015distilling,romero2015fitnets}. In this paradigm, the frozen MLLM supplies regional semantic supervision exclusively during training, whereas the student executes a unified, MLLM-free forward path during both training and inference.

\textbf{Offline regional semantics.} For each training image, we precompute and cache the structured textual response and final-layer hidden states from \Cref{eq:eq1}. Retaining the token-to-instance correspondence parsed from the structured response, we let $\mathcal{T}_n$ denote the set of response-token indices corresponding to the category name of candidate box $p_n \in P$. The regional teacher representation $t_n$ is obtained by mean-pooling the associated token hidden states and projecting them into the $C$-dimensional detector subspace:
\begin{equation}
t_n = \frac{1}{|\mathcal{T}_n|} \sum_{k \in \mathcal{T}_n} F_{t,k} W^t \in \mathbb{R}^{C}.
\label{eq:teacher_region}
\end{equation}
We define the valid candidate index set $\mathcal{V} \subseteq \{1, \dots, N\}$ to include all parsable entries that possess a nonempty category-token span ($|\mathcal{T}_n| > 0$) and a nonzero-area bounding box within the image boundaries. 

\textbf{Regional semantic distillation.} A lightweight adapter $h_\theta$ projects the spatially reshaped visual feature map $F_v$ to a $C$-dimensional semantic feature space, yielding $Z^v = h_\theta(F_v) \in \mathbb{R}^{H_f \times W_f \times C}$. For each valid teacher proposal $p_n$ ($n \in \mathcal{V}$), we extract the corresponding regional student representation $z_n \in \mathbb{R}^C$ via Region-of-Interest Alignment ($\operatorname{RoIAlign}$) followed by Global Average Pooling ($\operatorname{GAP}$):
\begin{equation}
z_n = \operatorname{GAP}\bigl(
\operatorname{RoIAlign}(Z^v, p_n)\bigr),
\label{eq:student_region}
\end{equation}
where $\operatorname{RoIAlign}$ extracts regional features
from $Z^v$ based on the spatially mapped proposal coordinates,
and $\operatorname{GAP}$ aggregates them into a regional
feature vector $z_n \in \mathbb{R}^{C}$.

To transfer MLLM-derived regional semantic knowledge to the student, we introduce an offline semantic distillation (OSD) loss that minimizes the squared Euclidean distance between the corresponding student and teacher representations:
\begin{equation}
\mathcal{L}_{\mathrm{OSD}} =
\frac{1}{\max(1,|\mathcal{V}|)}
\sum_{n \in \mathcal{V}} \|z_n-t_n\|_2^2,
\label{eq:osd}
\end{equation}
where $t_n$ denotes the fixed teacher representation excluded from gradient computation, and $\mathcal{L}_{\mathrm{OSD}}$
evaluates to zero when $\mathcal{V}=\emptyset$.
By penalizing discrepancies in both feature magnitude and direction, this objective facilitates regional semantic alignment without introducing an additional angular
alignment term.

The teacher proposals $p_n$ and their associated features $t_n$ are precomputed and cached offline for each training image, serving exclusively as region-level distillation supervision during training.
At inference, the student directly computes
$Z^v = h_\theta(F_v)$ and generates $Q_{\mathrm{prior}}$ from the full semantic feature map, eliminating the need for teacher proposals, and online MLLM inference.

\textbf{Prior-guided student queries.} Let $Q_0\in\mathbb{R}^{N_q\times C}$ be learned query embeddings and $Z^v_{\mathrm{flat}} \in \mathbb{R}^{N_v \times C}$ the flattened semantic feature map. With spatial positional encoding $E_{\mathrm{pos}} \in \mathbb{R}^{N_v \times C}$, the student generates scene-adaptive prior queries $Q_{\mathrm{prior}} \in \mathbb{R}^{N_q \times C}$:
\begin{equation}
\begin{aligned}
Q_{\mathrm{prior}}=Q_0+\operatorname{MHA}\bigl(&Q_0,\,
Z^v_{\mathrm{flat}}+E_{\mathrm{pos}},Z^v_{\mathrm{flat}}\bigr).
\end{aligned}
\label{eq:prior_queries}
\end{equation}
Unlike the shared learnable initialization $Q_0$, $Q_{\mathrm{prior}}$ depends on the current image. The student prior replaces $f_t$ in the MQ-Generator, yielding modality-specific queries through the same cross-attention form as \Cref{eq:eq5}:
\begin{equation}
q'^{\,m}=\operatorname{MHA}
\left(Q_{\mathrm{prior}},f^m,f^m\right),
\quad m\in\{v,e\}.
\label{eq:student_modality_queries}
\end{equation}
These $N_q\times C$ queries initialize their respective modality decoders. Thus, both configurations incorporate visible and event information during query generation, with MotionDet-SD deriving its semantic prior from $Z^v$ rather than live MLLM inference. 

\subsection{Motion-Discriminative Learning}
\label{sec:Motion Distinguishable Loss Guided Encoder}

While MLLM priors (or distilled student priors) localize semantically movable candidates, they cannot distinguish genuinely moving targets from stationary objects of the same category (e.g., parked cars). To suppress static semantic distractors and cross-modal sensor noise, we introduce Motion-Discriminative Learning (MDL) over the modality features $f^m$ (\Cref{eq:eq4}), comprising an Intra-modal Motion Distinguishable Loss (IMDL) and a Cross-modal Motion Distinguishable Loss (CMDL).

\textbf{Sample construction.} 
Let $P$ denote the set of MLLM-generated candidate boxes (cached offline for MotionDet-SD) and $\bar{P}$ denote the set of ground-truth moving-object boxes. 
Conventional IoU-based negative sampling (e.g., $\operatorname{IoU}<0.5$) may introduce ambiguous negatives, as proposals with low but nonzero overlap with moving targets may still contain partial motion cues. To mitigate such contamination, we adopt a strict zero-overlap criterion to construct the positive region set $\mathcal{S}^+$ and negative distractor set $\mathcal{S}^-$:
\begin{equation}
\begin{aligned}
\mathcal{S}^{+} &= \bar{P}, \\
\mathcal{S}^{-} &= \bigl\{p \in P :
\operatorname{area}(p \cap g)=0,\ 
\forall g \in \bar{P}\bigr\}.
\end{aligned}
\label{eq:mdl_sample_sets}
\end{equation}
Specifically, ground-truth moving boxes constitute positive samples, whereas MLLM-generated proposals with no spatial overlap with any annotated moving target constitute negative distractors. These distractors may include stationary objects with movable semantics (e.g., parked vehicles) and spurious background proposals arising from MLLM hallucinations. This criterion reduces motion ambiguity without introducing additional overlap thresholds and is applied exclusively to the auxiliary MDL objectives during training, leaving standard detection matching and query initialization unchanged. For each region in $\mathcal{S}^+$ and $\mathcal{S}^-$, we extract the corresponding regional representation from the spatially reshaped modality-specific feature map $f^m$, yielding positive features $\{f_{\mathrm{pos},i}^m\}_{i\in\mathcal{I}^+}$ and negative features $\{f_{\mathrm{neg},k}^m\}_{k\in\mathcal{I}^-}$, where $\mathcal{I}^+$ and $\mathcal{I}^-$ denote the respective sample index sets.

\textbf{Intra-modal Motion Distinguishable Loss.}  To enforce intra-class compactness among moving targets while enlarging their feature separation from static distractors within each modality, we define the valid intra-modal triplet set as $\mathcal{T} = \{(i, j, k) : i, j \in \mathcal{I}^+,\ i \neq j,\ k \in \mathcal{I}^-\}$. The Intra-modal Motion Distinguishable Loss (IMDL) for modality $m$ is formulated as:
\begin{equation}
\begin{aligned}
\mathcal{L}_{\mathrm{IMDL}}^m ={}& \frac{1}{\max(1, |\mathcal{T}|)} \sum_{(i,j,k) \in \mathcal{T}} \Bigl[ \tau \\
& + d\bigl(f_{\mathrm{pos},i}^m, f_{\mathrm{pos},j}^m\bigr) - d\bigl(f_{\mathrm{pos},i}^m, f_{\mathrm{neg},k}^m\bigr) \Bigr]_+,
\end{aligned}
\label{eq:eq7}
\end{equation}
where $d(\cdot, \cdot)$ denotes the Euclidean distance, $[a]_+ = \max(0, a)$, and $\tau$ is the margin hyperparameter. 
Notably, $\mathcal{L}_{\mathrm{IMDL}}^m$ pulls moving instances closer to each other relative to negative distractors without forcing diverse negative regions to collapse into a single cluster.
This formulation sharpens the discriminability of motion-specific cues within each modality, yielding a clearer decision boundary between genuine moving targets and static semantic noise.

\textbf{Cross-modal Motion Distinguishable Loss.}  To bridge the heterogeneity gap between RGB appearance and event motion streams, the Cross-modal Motion Distinguishable Loss (CMDL) aligns representations of the same moving target across modalities while repelling cross-modal negative pairs. Let $\bar{m}$ denote the complementary modality to $m$, and let $\mathcal{U} = \mathcal{I}^+ \times \mathcal{I}^-$ index the valid positive--negative pairs. CMDL is defined as:
\begin{equation}
\begin{aligned}
\mathcal{L}_{\mathrm{CMDL}}^m ={}& \frac{1}{\max(1, |\mathcal{U}|)} \sum_{(i,j) \in \mathcal{U}} \Bigl[ \tau + d\bigl(f_{\mathrm{pos},i}^{m}, f_{\mathrm{pos},i}^{\bar{m}}\bigr) \\
& - d\bigl(f_{\mathrm{pos},i}^{m}, f_{\mathrm{neg},j}^{\bar{m}}\bigr) - d\bigl(f_{\mathrm{neg},j}^{m}, f_{\mathrm{pos},i}^{\bar{m}}\bigr) \Bigr]_+.
\end{aligned}
\label{eq:eq9}
\end{equation}
Averaging $\mathcal{L}_{\mathrm{IMDL}}^m$ and $\mathcal{L}_{\mathrm{CMDL}}^m$ over $m \in \{v, e\}$ yields the overall objectives $\mathcal{L}_{\mathrm{IMDL}}$ and $\mathcal{L}_{\mathrm{CMDL}}$ (where empty index sets contribute zero loss). Crucially, whereas $\mathcal{L}_{\mathrm{OSD}}$ (\Cref{eq:osd}) transfers category-level semantics into the adapter feature $Z^v$, MDL operates on $f^m$ to enforce motion-level discriminability.

\subsection{Motion Object Detection and Optimization}
The modality decoders are initialized with the hybrid MLLM-guided queries $q_i'^{m}$ in the online configuration (or the student prior-guided queries $q_{\mathrm{SD},i}'^{\,m}$ in MotionDet-SD). Let $u_i^m \in \mathbb{R}^C$ denote the current decoder query feature for the $i$-th query, and $\hat{q}_i^m \in [0,1]^2$ denote its normalized 2D reference point. 
For a single feature level, deformable cross-attention
over the spatially reshaped feature map $f^m$ is formulated as:
\begin{equation}
\begin{aligned}
s_{ihk}^m &= \phi(\hat{q}_i^m)
             + \Delta p_{hk}^m(u_i^m), \\
D_i^m &= \sum_{h=1}^{H_a} W_h^m
\left[
\sum_{k=1}^{K_s}
a_{ihk}^m W_h^{\prime m} f^m(s_{ihk}^m)
\right],
\end{aligned}
\label{eq:eq10}
\end{equation}
where $H_a$ and $K_s$ denote the number of attention heads and sampling points per head, respectively.
The sampling offsets $\Delta p_{hk}^m(u_i^m)$ and attention logits are predicted through learnable affine projections of $u_i^m$. The attention weights $a_{ihk}^m$ are normalized via softmax over the sampling points within each head, satisfying $\sum_{k=1}^{K_s} a_{ihk}^m = 1$.
Thus, the query controls both where to sample and how to weight sampled features. The map $\phi$ converts reference points to feature-grid coordinates, and sampling uses bilinear interpolation.

Since the visual and event decoders share aligned query indices, their final output representations are fused via element-wise addition:
\begin{equation}
F_i^{\mathrm{fuse}}=F_i^v+F_i^e,
\label{eq:eq11}
\end{equation}
where $F_i^{\mathrm{fuse}}$ integrates complementary appearance and motion information, yielding rich multimodal representations for subsequent object detection. The fused features are subsequently fed into the detection head to predict target categories and bounding boxes. The overall framework is optimized end-to-end by combining the detection loss, MDL objectives, and optional OSD supervision:
\begin{equation}
\begin{aligned}
\mathcal{L}={}\mathcal{L}_{\mathrm{det}}+
\lambda(\mathcal{L}_{\mathrm{IMDL}}+\mathcal{L}_{\mathrm{CMDL}})
+\gamma\mathcal{L}_{\mathrm{OSD}},
\end{aligned}
\label{eq:eq12}
\end{equation}
where $\lambda$ and $\gamma$ serve as balancing hyperparameters for MDL and OSD, respectively. Specifically, $\mathcal{L}_{\mathrm{det}}$ follows the standard bipartite matching, focal classification, and bounding-box regression objectives of the base Deformable DETR detector. The online configuration omits semantic distillation ($\gamma = 0$), whereas MotionDet-SD enables it ($\gamma > 0$) during training. Across both operational modes, definitive motion supervision is provided entirely by ground-truth detection annotations, ensuring that motion learning remains independent of teacher-derived semantic priors.
We use the Deformable DETR detector~\cite{DBLP:conf/iclr/ZhuSLLWD21}.

\textbf{Training Protocol and Inference Pipeline.}
Our framework supports both online MLLM-guided inference and latency-sensitive MLLM-free inference via MotionDet-SD.
In the online configuration, the MLLM provides semantic priors for query initialization, while the detector is optimized using detection and motion-discriminative objectives.
For MotionDet-SD, a frozen MLLM is invoked offline to cache candidate boxes $P$ and regional teacher targets $t_n$ from training RGB images (\Cref{eq:eq1,eq:teacher_region}).
During student training, regional features $z_n$ are extracted from the adapted visual semantic map $Z^v=h_\theta(F_v)$ using cached proposals and aligned with teacher targets through the OSD loss (\Cref{eq:student_region,eq:osd}).
At inference, the student combines distilled semantic features $Z^v_{\mathrm{flat}}$ with learnable queries $Q_0$ to generate scene-adaptive priors $Q_{\mathrm{prior}}$, which subsequently interact with modality-specific features $f^m$ to initialize the respective deformable DETR decoders (\Cref{eq:prior_queries,eq:student_modality_queries}).
Consequently, MotionDet-SD retains the semantic knowledge distilled from the MLLM while eliminating the need for online MLLM inference and teacher-dependent operations, thereby reducing inference overhead.
The MLLM-free baseline adopts the same student architecture and training protocol as MotionDet-SD, differing only in the absence of OSD supervision ($\gamma=0$).

\section{Experiments}  \label{experiments}

\subsection{Datasets and Evaluation Protocol}
We conducted experiments on the DSEC-MOD \cite{10161563} and DELIVER-MOD \cite{zhang2023delivering} datasets: 

\textbf{DSEC-MOD.} This dataset is one of the largest available benchmarks for moving object detection in driving scenarios. In our experiments, we adopt the dataset from \cite{10161563}, which includes three illumination conditions—daytime, dusk, and nighttime—and consists of 16 sequences with a total of 13,314 frames. Among them, 11 sequences ($10,495$ frames) are used for training, while the remaining 5 sequences ($2,819$ frames) are reserved for testing.

\textbf{DELIVER-MOD.} 
The DELIVER \cite{zhang2023delivering} is a large-scale multimodal segmentation dataset, including visible light, event, depth, and LiDAR modalities from the CARLA simulator. It contains $7,885$ front-view samples. For the MOD task, we extend annotations to include bounding boxes and motion states. 
Initially, segmentation labels are converted into bounding boxes, and additional targets missed in segmentation are identified using YOLO. Static objects are filtered out based on their category, and moving objects are annotated through the variation between consecutive visible light and event frames, with cross-validation to ensure accuracy. The extended dataset includes five categories (Bus, Truck, TwoWheeler, Cars, and Pedestrian), with $6,080$ image pairs ($1042 \times 1042$ resolution), split into $4,650$ training and $1,430$ testing samples.

\begin{figure}[t!]
    \centerline{\includegraphics[width=1.\linewidth]{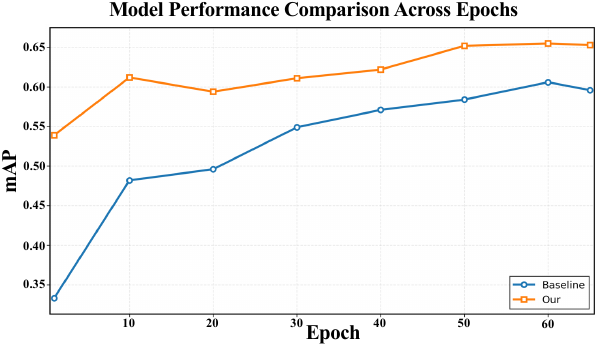}}
    \vspace{-1.em}
    \caption{The curves evaluate our proposed framework against the stochastically initialized baseline, highlighting the superior initial accuracy and accelerated convergence achieved during the training phase.}
    \label{fig:lines}
\end{figure}

\textbf{Implementation Details.}
All experiments are implemented in PyTorch and conducted on NVIDIA RTX A6000 GPUs. We adopt ResNet-50~\cite{7780459} as the modality-specific feature backbone and follow the Transformer encoder--decoder architecture of Deformable DETR~\cite{DBLP:conf/iclr/ZhuSLLWD21} with feature channel width $C = 256$. We employ Qwen-VL (7B)~\cite{bai2023qwenvl} as the frozen MLLM to generate semantic-spatial priors (in the online setting) and cached regional targets (in MotionDet-SD). The total decoder query budget is fixed to $N_q = 300$: the online configuration combines MLLM-guided queries with learnable baseline queries to maintain a total of $300$ queries, whereas MotionDet-SD directly initializes $N_q = 300$ prior-guided student queries $q_{\mathrm{SD}}'^{\,m}$. In the composite objective (\Cref{eq:eq12}), the MDL balancing weight is set to $\lambda = 0.05$ (see ablation in~\Cref{tab:lamda}). For MotionDet-SD, the offline semantic distillation weight is set to $\gamma = 0.1$ (while $\gamma = 0$ for the online configuration). Models are trained end-to-end for $80$ epochs (with convergence typically reached around $50$ epochs, as shown in~\Cref{fig:lines}) using the Adam optimizer with a batch size of $4$. Following standard DETR training recipes~\cite{DBLP:conf/iclr/ZhuSLLWD21}, the initial learning rate is set to $2 \times 10^{-4}$ for the Transformer detector and $1 \times 10^{-4}$ for the ResNet backbones, with both decayed by a factor of $0.1$ at the $40$th epoch.

\textbf{Evaluation Metrics.}
Following standard multimodal detection protocols~\cite{10.1007/978-3-031-20077-9_9}, we evaluate detection performance using the COCO-style mean Average Precision ($\text{mAP}$). Additionally, we report $\mathrm{AP}_{50}$ and $\mathrm{AP}_{75}$, which correspond to the performance evaluated at strict IoU thresholds of $0.50$ and $0.75$, respectively.

\begin{table}[t!]
    \caption{Performance comparison of our framework using different MLLM priors on the DSEC-MOD dataset.}
    \centering
    \centering
\renewcommand\arraystretch{1.} 
\resizebox{0.48\textwidth}{!}{
\setlength\tabcolsep{8pt} 
\begin{tabular}{l|c|ccc}
    \toprule
    \multirow{2.5}{*}{MLLM Variant} & MLLM-only & \multicolumn{3}{c}{Final Model } \\
    \cmidrule(lr){3-5}
    & $\mathrm{AP}_{50}$ & $\mathrm{AP}_{50}$ & $\mathrm{AP}_{75}$ & $\mathrm{mAP}$ \\
    \midrule
    Our (w/o MLLM)      & --    & 60.6  & 39.1  & 36.1 \\
    + BLIP3$_\text{8B}$     & 19.6 & 61.4  & 40.5  & 36.8 \\
    + LLaVA-1.5$_\text{7B}$ & 20.3 & 62.3  & 40.8  & 37.3 \\
    + Qwen-VL$_\text{7B}$   & \textbf{21.5} & \textbf{65.6}  & \textbf{46.2}  & \textbf{42.8} \\
    \bottomrule
\end{tabular}
}
    \label{tab:merged_mllm}
    \vspace{-.5em}
\end{table}

\subsection{Evaluation of MLLM Guidance and Semantic Distillation}
To establish a baseline for semantic guidance, we first evaluate the MLLM-only (zero-shot) detection capability in a training-free setting. 
As shown in~\Cref{tab:merged_mllm}, the standalone detection performance of BLIP-3 (8B)~\cite{xue2024xgen}, LLaVA-1.5 (7B)~\cite{liu2024improved}, and Qwen-VL (7B)~\cite{bai2023qwenvl} is severely constrained, with the top-performing Qwen-VL achieving only $21.5\%$ $\mathrm{AP}_{50}$. 
This deficiency is primarily attributed to the fact that MLLMs process single-frame images without temporal context. Consequently, they lack the ``motion-capture" capability required to distinguish between moving targets and static background objects of the same category. Relying solely on static semantic priors without perceiving pixel-level temporal changes proves insufficient for the MOD task.

In contrast, our proposed framework leverages motion discriminative features learned through multimodal training. 
As shown in the first row of ~\Cref{tab:merged_mllm}, even without MLLM-guided initialization, our base architecture achieves $60.6\%$ $\mathrm{AP}_{50}$—nearly tripling the accuracy of the standalone MLLM. 
This significant leap underscores the efficacy of the event modality in capturing high-fidelity motion signatures and the necessity of feature-level training for dynamic scenes. 
By further integrating MLLM-derived semantic priors for query initialization via the online configuration, performance reaches a peak of $65.6\%$ $\mathrm{AP}_{50}$. This demonstrates that while MLLMs cannot solve MOD independently, their high-level semantic reasoning provides an invaluable ``coarse" localization prior that effectively steers our trained detector toward motion-relevant regions.

Furthermore, we evaluate the effectiveness of the proposed offline semantic distillation strategy (MotionDet-SD). As shown in \Cref{tab:sota}, MotionDet-SD achieves $64.4\%$ $\mathrm{AP}_{50}$, retaining $76.0\%$ of the performance gain achieved by the online MLLM-guided model over the MLLM-free baseline, while reducing inference latency from $411.5$ to $83.2$ ms/img. These results demonstrate that offline semantic distillation effectively transfers MLLM-derived regional semantic priors to the student adapter, preserving semantic guidance without online MLLM inference and achieving a favorable accuracy--efficiency trade-off.

\begin{figure}[t!]
    \centerline{\includegraphics[width=1\linewidth]{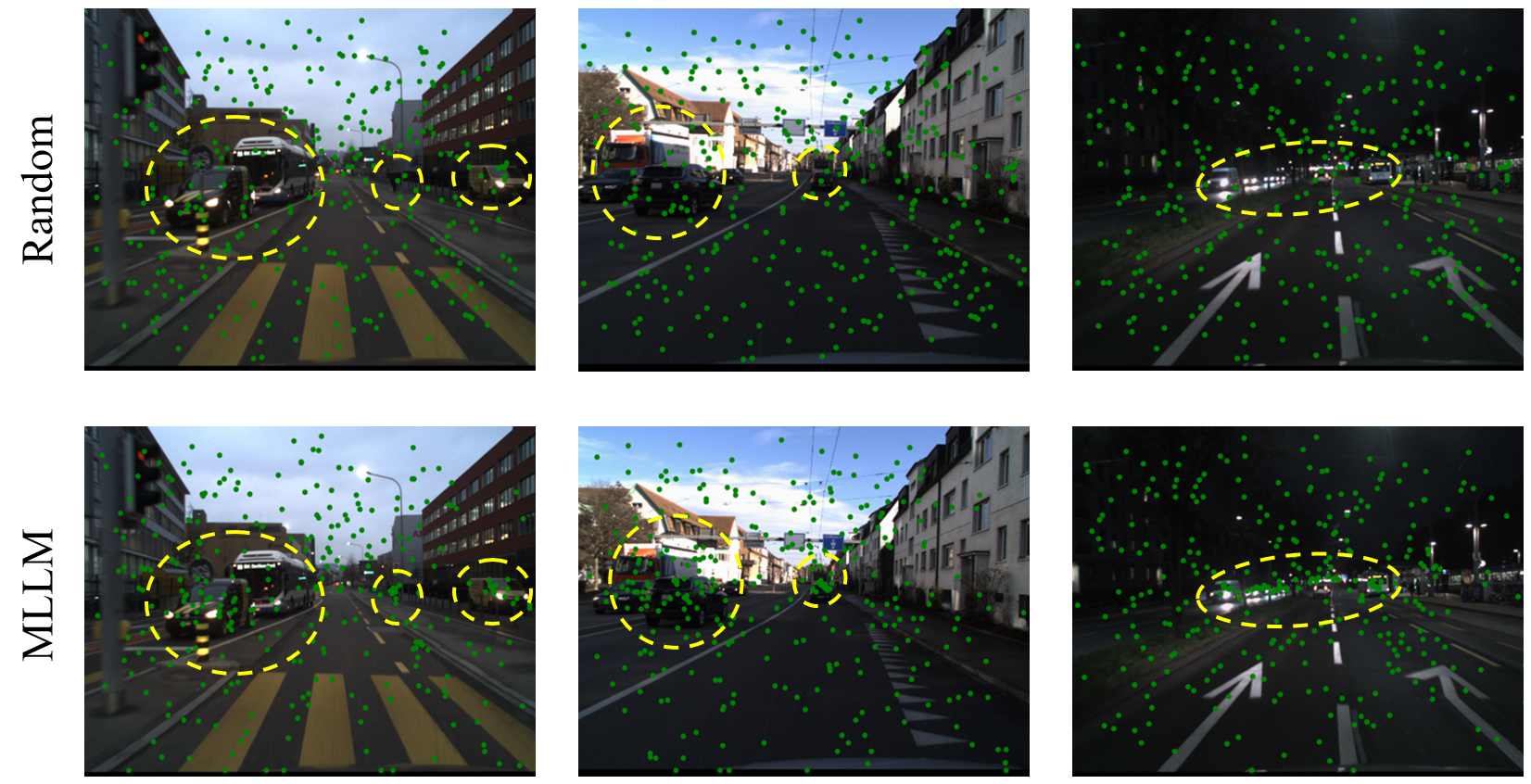}}
    \vspace{-1.em}
    \caption{Three examples to visualize the query initialization results, demonstrating that the use of MLLMs enables the generation of more query points on moving objects.}
    \label{fig:point}
\end{figure}

The advantages of this synergistic approach are further substantiated by the training trajectories illustrated in~\Cref{fig:lines}. Compared to the stochastically initialized baseline, our MLLM-guided framework facilitates a critical ``warm start", characterized by a markedly higher initial AP and significantly accelerated convergence. 
This is qualitatively confirmed in~\Cref{fig:point}. 
In contrast to the stochastic and scattered distribution of random queries in~\Cref{fig:point}(a), the MLLM-guided queries in~\Cref{fig:point}(b) are densely concentrated on actual moving vehicles.

\begin{table}[t]
    \caption{Sensitivity of MotionDet-SD performance to the OSD weight $\gamma$ on the DSEC-MOD dataset.}
    \centering
    \centering
\renewcommand\arraystretch{1.1}
\setlength\tabcolsep{11pt}
\resizebox{1\linewidth}{!}{
\begin{tabular}{ccccccc}
    \hline
    $\gamma$ & 0 & 0.05 & 0.1 & 0.2 & 0.5 \\
    \hline
    $\mathrm{AP}_{50}$ & 60.6 & 62.8 & \textbf{64.4} & 63.1 & 61.8 \\
    \hline
\end{tabular}
}
    \label{tab:gamma_osd}
\end{table}

\begin{table}[t]
    \caption{Performance comparison by using $\mathcal{L}_\text{IMDL}$, $\mathcal{L}_\text{CMDL}$ or both tested on the DSEC-MOD dataset.}
    \centering
    \centering
\renewcommand\arraystretch{1.}
\setlength\tabcolsep{15pt}
\resizebox{1\linewidth}{!}{
\begin{tabular}{cc|ccc}
    \hline
    $\mathcal{L}_\text{IMDL}$   &  $\mathcal{L}_\text{CMDL}$   &     $\mathrm{AP}_{50}$        &      $\mathrm{AP}_{75}$   &  $\mathrm{mAP}$ \\
   \hline
    $\times$      &     $\times$     &  62.9         &     41.0     &    38.7  \\
    $\checkmark$  &     $\times$     &   63.5        &      41.3   &  39.0 \\
    $\times$      &     $\checkmark$ &    63.9        &     41.5   &  39.1  \\
    $\checkmark$  &     $\checkmark$ &     \textbf{65.6}    & \textbf{46.2}    & \textbf{42.8}  \\
    \hline
\end{tabular}
}

    \label{tab:loss}
\end{table}

\begin{table}[t]
    \caption{Performance trend of our approach under different $\lambda$ tested on the DSEC-MOD dataset.}
    \centering
    \centering
\renewcommand\arraystretch{1.}
\setlength\tabcolsep{11pt}
\resizebox{1\linewidth}{!}{
\begin{tabular}{ccccccc}
    \hline
$\lambda$   & 0.02 & 0.05 & 0.08 & 0.1 & 0.2 & 0.5 \\
    \hline
    $\mathrm{AP}_{50}$   & 64.9    & \textbf{65.6}    & 65.3    & 64.7 &  64.2 & 63.7 \\
    \hline
\end{tabular}
}
    \label{tab:lamda}
\end{table}

\textbf{Ablation on OSD weight $\gamma$.}
We investigate the sensitivity of MotionDet-SD to the semantic distillation weight $\gamma$ in \Cref{eq:eq12}. As shown in \Cref{tab:gamma_osd}, disabling OSD ($\gamma=0$) yields $60.6\%$ $\mathrm{AP}_{50}$, corresponding to the MLLM-free baseline under the same student architecture and training protocol. Increasing $\gamma$ to $0.1$ improves $\mathrm{AP}_{50}$ to $64.4\%$, a gain of $3.8$ percentage points. However, further increasing $\gamma$ degrades performance, suggesting that excessive semantic supervision may interfere with task-specific motion learning. Accordingly, we set $\gamma=0.1$ for MotionDet-SD.

\subsection{Evaluation on Motion-Discriminative Learning}
Table~\ref{tab:loss} presents the ablation study results of motion-discriminative learning by incorporating the loss functions 
\( \mathcal{L}_\text{IMDL} \), \( \mathcal{L}_\text{CMDL} \), or their combination. As can be observed, introducing either \( \mathcal{L}_\text{IMDL} \) or 
\( \mathcal{L}_{CMDL} \) leads to noticeable performance gains, achieving improvements of $0.6\%$ and $1.0\%$ in $\mathrm{AP}_{50}$, respectively.
As discussed earlier, 
\( \mathcal{L}_\text{IMDL} \) enhances the discriminability of motion-related features within each modality, while \( \mathcal{L}_\text{CMDL} \) promotes better cross-modal feature alignment for moving objects, thereby improving detection performance. When both losses are jointly applied, the model achieves further substantial improvements, particularly on $\mathrm{AP}_{75}$ and mAP, with gains of $5.2\%$ and $4.1\%$, respectively. These results convincingly demonstrate the effectiveness of the proposed motion-discriminative learning strategy for moving object detection. 

\textbf{Ablation on MDL weight $\lambda$.}
Table~\ref{tab:lamda} reports the performance variations under different values of the MDL weight $\lambda$ in Eq.~\eqref{eq:eq12}. The best performance, achieving $65.6\%$ $\mathrm{AP}_{50}$, is obtained when 
$\lambda=0.05$. We observe that as 
$\lambda$ decreases, its contribution becomes less effective, since excessively small values weaken the influence of \( \mathcal{L}_\text{IMDL} \) and \( \mathcal{L}_\text{CMDL} \). Conversely, overly large values of $\lambda$ adversely affect the detection loss 
\( \mathcal{L}_{\mathrm{det}} \), resulting in degraded detection performance.

\begin{table*}[t!]
    \caption{Performance comparison with the state-of-the-art approaches tested on the DSEC-MOD and DELIVER-MOD datasets.}
    \centering
    \centering
\renewcommand\arraystretch{1.}
\setlength\tabcolsep{15pt}
\resizebox{1\linewidth}{!}{%
\begin{tabular}{l|ccc|ccc|c}
    \hline
    \multirow{2}{*}{Method}  &  \multicolumn{3}{c|}{DSEC-MOD} &  \multicolumn{3}{c|}{DELIVER-MOD} &  Latency\\
    & $\mathrm{AP}_{50}$ & $\mathrm{AP}_{75}$ & $\mathrm{mAP}$ & $\mathrm{AP}_{50}$ & $\mathrm{AP}_{75}$ & $\mathrm{mAP}$ & (ms/img)\\
    \hline
    ProbEn3 \cite{10.1007/978-3-031-20077-9_9}$_{\text{(ECCV'22)}}$                & 25.3   & 13.0  & 11.4     & 20.9 & 10.8 & 8.8 & 146.7\\
    RENet \cite{10161563}$_{\text{(ICRA'23)}}$                 & 38.4   & \textbackslash     & \textbackslash     & 26.3 & \textbackslash & \textbackslash & 122.1 \\
    FPN-Fusion \cite{9812059}$_{\text{(ICRA'22)}}$            & 32.3   & 12.6     & \textbackslash     & 18.0 & \textbackslash & \textbackslash & 260.0 \\
    YOLOv7  
    \cite{10818066}$_{\text{(IRC'24)}}$                  & 58.0   & \textbackslash  & \textbackslash  & \textbackslash & \textbackslash & \textbackslash & 45.0 \\
    CAFR \cite{cao2024embracing}$_{\text{(ECCV'24)}}$                  & 53.4   & 45.5  & 33.2  & 41.5 & \textbf{17.9} & \textbf{14.3} & 143.8\\
    EOLO \cite{cao2023chasing}$_{\text{(ICRA'24)}}$                  & 42.8   & 22.4  & 18.5  & 36.4 & 12.5 & 8.7 & 156.8 \\
    FlexEvent~\cite{lu2025flexevent}$_\text{(NeurIPS'25)}$                  & 59.2   & 40.3  & 36.9  & \textbackslash & \textbackslash & \textbackslash & 112.4 \\
    
   \hline
     MotionDet (w/o LLM)     &    60.6         &      39.1     &    36.1   &  46.2      &  11.4     & 9.2  & 80.6   \\
     MotionDet-SD (Offline MLLM) &    64.4         &      44.8     &    41.5   &  48.3      &  12.4     & 9.8  & 83.2   \\ 
    MotionDet(Online MLLM)     &    \textbf{65.6}    & \textbf{46.2}    & \textbf{42.8}   &  \textbf{49.2}      &  12.9     & 10.1   & 411.5  \\
    \hline
\end{tabular}
}
    \label{tab:sota}
\end{table*}

\begin{figure*}[t!]
    \centering    \centerline{\includegraphics[width=0.9\linewidth]{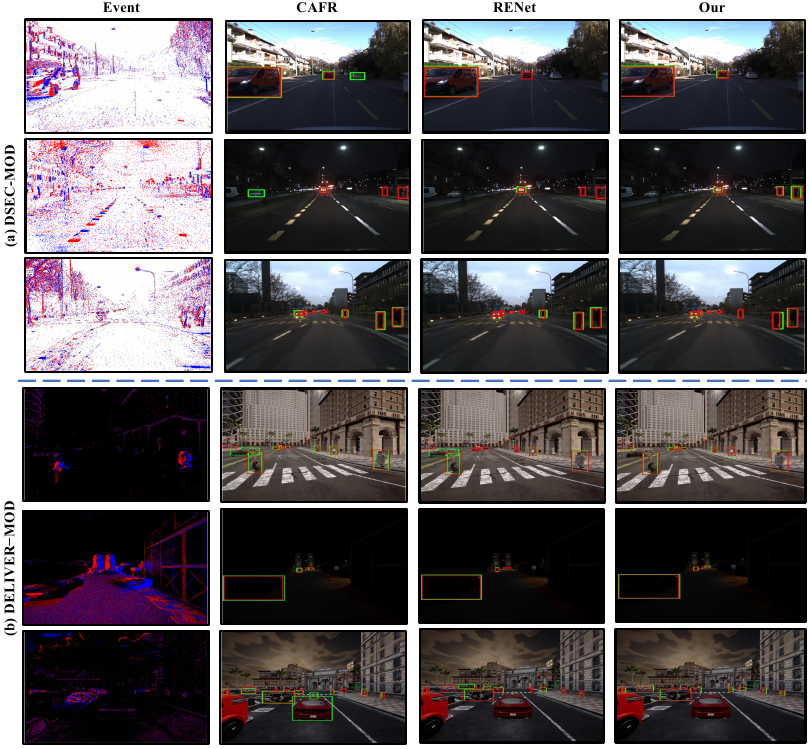}}
    \caption{Qualitative comparison of moving object detection performance on the DSEC-MOD and DELIVER-MOD benchmarks. Red and green bounding boxes denote the ground truth and model predictions, respectively.}
    \label{fig:compare}
\end{figure*}

\begin{figure*}[ht!]
    \centering
    \includegraphics[width=0.9\linewidth]{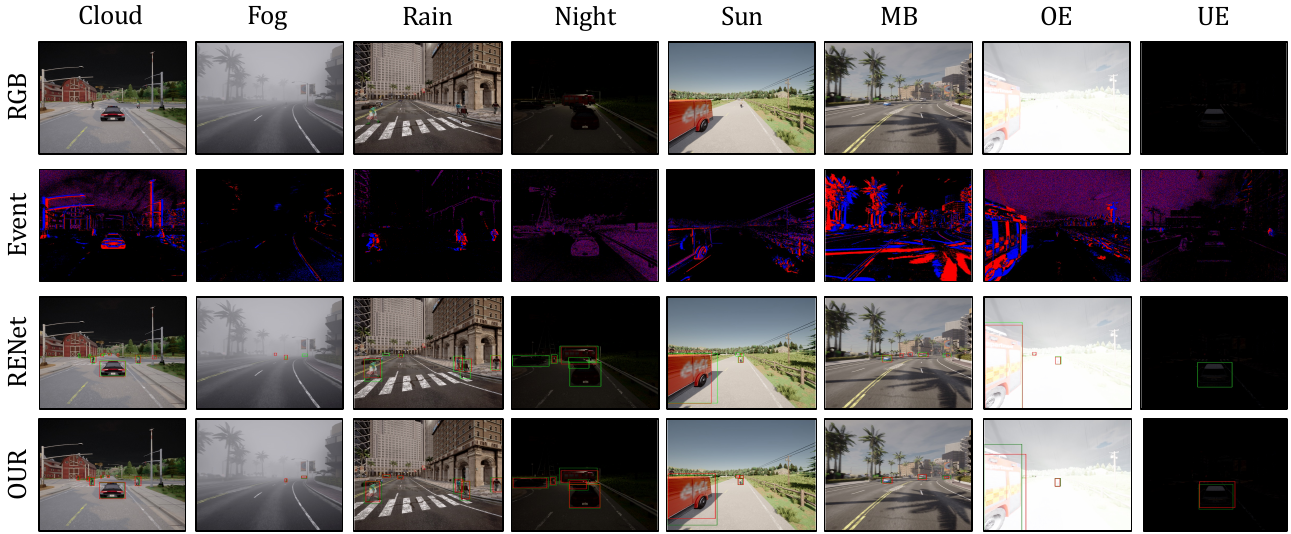}
    \caption{Visual comparisons across diverse adverse weather conditions and modality degradations on the DELIVER-MOD dataset. The visualization covers five weather-driven scenarios and three partial sensor failures (MB: Motion Blur, OE: Overexposure, UE: Underexposure). Green and red bounding boxes denote the ground truth and model predictions, respectively.}
    \label{fig:sotafig}
\end{figure*}

\subsection{Comparison with State-of-the-Art Methods}
We compare our framework with representative state-of-the-art methods, including ProbEn3, RENet, FPN-Fusion, YOLOv7, CAFR, EOLO, and FlexEvent, on the DSEC-MOD and DELIVER-MOD benchmarks. The quantitative results, summarized in~\Cref{tab:sota}, were obtained using publicly available implementations under unified training protocols, ensuring a fair comparison.
On DSEC-MOD, MotionDet (Online MLLM) achieves the best performance across all evaluation metrics, with $65.6\%$ $\mathrm{AP}_{50}$, $46.2\%$ $\mathrm{AP}_{75}$, and $42.8\%$ mAP. On DELIVER-MOD, it also attains the highest $\mathrm{AP}_{50}$ of $49.2\%$, demonstrating competitive performance under diverse environmental conditions. 
These improvements highlight the complementary benefits of MLLM-guided semantic priors and motion-discriminative learning.
Notably, MotionDet-SD achieves competitive detection accuracy without online MLLM inference, reaching $64.4\%$ and $48.3\%$ $\mathrm{AP}_{50}$ on DSEC-MOD and DELIVER-MOD, respectively, further demonstrating the effectiveness of the proposed offline semantic distillation strategy.

\subsection{Distillation Efficacy and Accuracy--Latency Trade-off}
As shown in \Cref{tab:sota}, online MLLM guidance improves $\mathrm{AP}_{50}$ on DSEC-MOD from $60.6\%$ to $65.6\%$, but increases inference latency from $80.6$ to $411.5$ ms/img. In contrast, MotionDet-SD achieves $64.4\%$ $\mathrm{AP}_{50}$ at $83.2$ ms/img, retaining $76.0\%$ of the online model's accuracy gain while reducing inference latency by $79.8\%$. On DELIVER-MOD, MotionDet-SD achieves $48.3\%$ $\mathrm{AP}_{50}$, only $0.85$ percentage points below the online model.
Under the same student architecture and training protocol, enabling OSD improves $\mathrm{AP}_{50}$ by $3.8$ percentage points over the MLLM-free baseline, supporting the effectiveness of semantic knowledge transfer. By eliminating online MLLM inference, MotionDet-SD preserves much of the benefit of semantic guidance while substantially reducing computational latency, achieving a favorable accuracy--efficiency trade-off for moving-object detection.

\subsection{Qualitative Comparison and Visual Analysis}
\Cref{fig:compare} illustrates a comparative qualitative analysis of the detection results produced by CAFR, RENet, and our proposed framework across both the DSEC-MOD and DELIVER-MOD datasets. We evaluate the models across a spectrum of challenging scenarios, spanning various illumination conditions—including daytime and nighttime—and diverse urban topographies such as driving lanes and pedestrian zebra crossings. The visualization specifically highlights the detection of small-scale moving objects, which are particularly susceptible to sensor noise and environmental ambiguity in multimodal data. As shown in the comparative results, CAFR frequently suffers from false activations, incorrectly categorizing stationary or partially static background structures as moving targets. Conversely, RENet exhibits a higher rate of false negatives, failing to localize moving objects in cluttered or low-visibility sequences. In contrast, our approach successfully localizes nearly all moving objects with high precision while maintaining a remarkably low false-positive rate for stationary elements. This superior performance is directly attributable to the synergy of MLLM-based semantic anchors and our motion-discriminative learning strategy, which collectively provide the high-level intelligence and feature-level discriminability required for robust and accurate motion object detection.

\subsection{Robustness Analysis}

To assess the robustness of MotionDet under challenging conditions, we conduct qualitative evaluations on DELIVER-MOD, covering five adverse weather conditions and three sensor degradation scenarios: motion blur (MB), overexposure (OE), and underexposure (UE). As illustrated in \Cref{fig:sotafig}, RENet exhibits localization errors and missed detections, particularly under motion blur and overexposure. In contrast, MotionDet maintains more accurate object localization across the evaluated scenarios, suggesting improved robustness to environmental variations and modality degradation. These results are consistent with the complementary contributions of semantic-guided query initialization and motion-discriminative learning, which exploit RGB--event information to distinguish moving targets from background interference.

Furthermore, we consider the impact of MLLM-generated proposals that incorrectly localize objects or include stationary distractors. During training, MDL employs a strict zero-overlap criterion to select negative regions from MLLM proposals, while ground-truth moving-object boxes serve as positives. This strategy reduces the risk of assigning partially overlapping moving-object regions as negatives, encouraging motion-discriminative representations despite imperfect semantic proposals. At inference, the online model combines MLLM-guided and learnable queries, whereas MotionDet-SD generates modality-specific queries from distilled semantic priors without online MLLM inference. In both configurations, final predictions are determined by the trained detector rather than directly inherited from MLLM proposals, mitigating their potential influence on moving-object detection.

\section{Conclusion}  \label{conclusion}
This paper proposes MotionDet, an MLLM-guided visible--event moving object detection framework that integrates semantic prior guidance with motion-discriminative learning. 
Specifically, our approach leverages MLLM-derived semantic representations to generate informative modality-specific object queries, facilitating the integration of complementary appearance and motion cues. Furthermore, we introduce a Motion-Discriminative Learning (MDL) module comprising intra-modal and cross-modal objectives to enhance motion discrimination and feature alignment across modalities.
To reduce the computational overhead of online MLLM inference, we further develop MotionDet-SD, which transfers MLLM-derived regional semantic priors into a lightweight student query generator through offline semantic distillation, enabling MLLM-free inference.
Extensive experiments on DSEC-MOD and DELIVER-MOD demonstrate competitive detection performance across diverse driving scenarios. Furthermore, MotionDet-SD preserves much of the accuracy benefit of online MLLM guidance while substantially reducing inference latency, achieving a favorable accuracy--efficiency trade-off.

{
\bibliographystyle{IEEEtran}
\bibliography{main}
}

\newpage



\end{document}